%% file: main.tex
\documentclass[letterpaper]{article}
\usepackage{aaai2027}
\usepackage[hyphens]{url}
\usepackage{graphicx}
\usepackage{natbib}
\usepackage{caption}
\usepackage{booktabs}
\usepackage{multirow}
\usepackage{array}
\usepackage{amsmath}
\usepackage{amssymb}
\input{math_commands}

\title{Beyond Pointwise: Learning Global Ranking Preferences for Efficient LLM Reranking}

\author{
    Lei Huang,
    Jingrong Xie,
    Peiying Wang,
    Jiawei Li,
    Xianglong Zhai
}

\affiliations{
    Meituan\\
    Beijing, China\\
    \{huanglei45, xiejingrong, wangpeiying03, lijiawei54, zhaixianglong02\}@meituan.com
}

\begin{document}
\maketitle
\input{sections/00_abstract}
\input{sections/01_introduction}
\input{sections/02_related_work}
\input{sections/03_method}
\input{sections/04_experimental_setup}

\input{sections/05_main_results}
\input{sections/06_analysis}
\input{sections/07_conclusion}
\bibliography{references}
\end{document}

%% file: math_commands.tex
\newcommand{\glop}{\textsc{GloP}}
\newcommand{\Dq}{\mathcal{D}_q}
\newcommand{\Pq}{\mathcal{P}_q}
\newcommand{\Lce}{\mathcal{L}_{\mathrm{CE}}}
\newcommand{\Lrank}{\mathcal{L}_{\mathrm{rank}}}
\newcommand{\Ljoint}{\mathcal{L}_{\mathrm{GloP}}}

%% file: sections/00_abstract.tex
\begin{abstract}
Large language model rerankers predominantly follow pointwise or listwise paradigms. Pointwise rerankers score query--passage pairs independently and therefore support parallel inference, but conventional pointwise training does not directly constrain within-query candidate ordering. Listwise rerankers expose candidates jointly and learn such global ranking preferences, but their candidate windows and sequential ranking generation incur substantially higher latency. \textit{Does learning global ranking preferences necessarily require costly listwise inference?} We answer this question with \textbf{\glop{}}, which decouples comparison-aware training from listwise deployment. During training, \glop{} groups candidates by query, derives all strict ranking preferences implied by each observed candidate ordering, and applies RankNet to token-derived scores alongside token cross-entropy. At inference, query grouping and the ranking loss are removed, and the model scores candidates independently as in pointwise reranking. Across three backbones on BEIR, BRIGHT, and TREC-DL, \glop{} consistently outperforms its pointwise and listwise counterparts while maintaining pointwise-level inference efficiency. Against strong baselines, it achieves the highest average NDCG@10 on each benchmark, outperforming representative pointwise and listwise rerankers as well as rerankers enhanced with chain-of-thought reasoning. Applied as a plug-in objective, \glop{} also improves 11 of 12 aggregate results for existing fine-tuned rerankers. These findings show that global ranking preferences can strengthen ranking effectiveness without importing listwise computation into deployment.
\end{abstract}

%% file: sections/01_introduction.tex
\section{Introduction}

Reranking determines which retrieved passages are prioritized for downstream use in retrieval-augmented generation systems. Given a query and a first-stage candidate set, a reranker must recover relevance distinctions missed by the retriever. Large language models (LLMs) have strengthened this stage, but current designs expose a practical tension between comparison-aware ranking and deployment efficiency.

Pointwise rerankers independently score each query--passage pair and can batch candidates in parallel. However, supervising each pair in isolation does not directly teach the model how candidates for the same query should be ordered. We refer to all strict within-query comparisons induced by the observed ordering as \emph{global ranking preferences}. Listwise rerankers learn from this information by jointly processing candidates and generating an ordering. RankGPT and RankZephyr demonstrate the effectiveness of this formulation \citep{sun2023rankgpt,pradeep2023rankzephyr}, but long candidate contexts, multi-token permutation generation, and sequential sliding windows lead to substantially higher inference latency.

\suppressfloats[t]
\begin{figure}[!t]
    \centering
    \includegraphics[width=0.92\columnwidth]{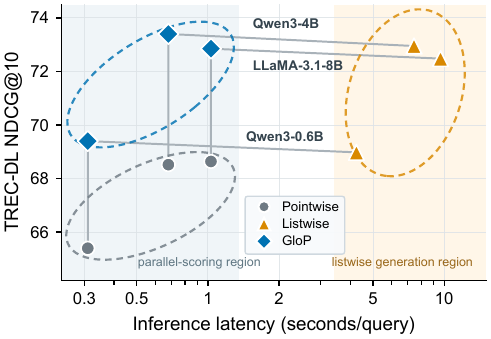}
    \caption{Average TREC-DL NDCG@10 versus inference latency for pointwise, listwise, and \glop{} reranking. \glop{} retains pointwise latency while capturing listwise gains.}
    \label{fig:latency_quality}
\end{figure}

\begin{figure*}[t]
    \centering
    \includegraphics[width=\textwidth]{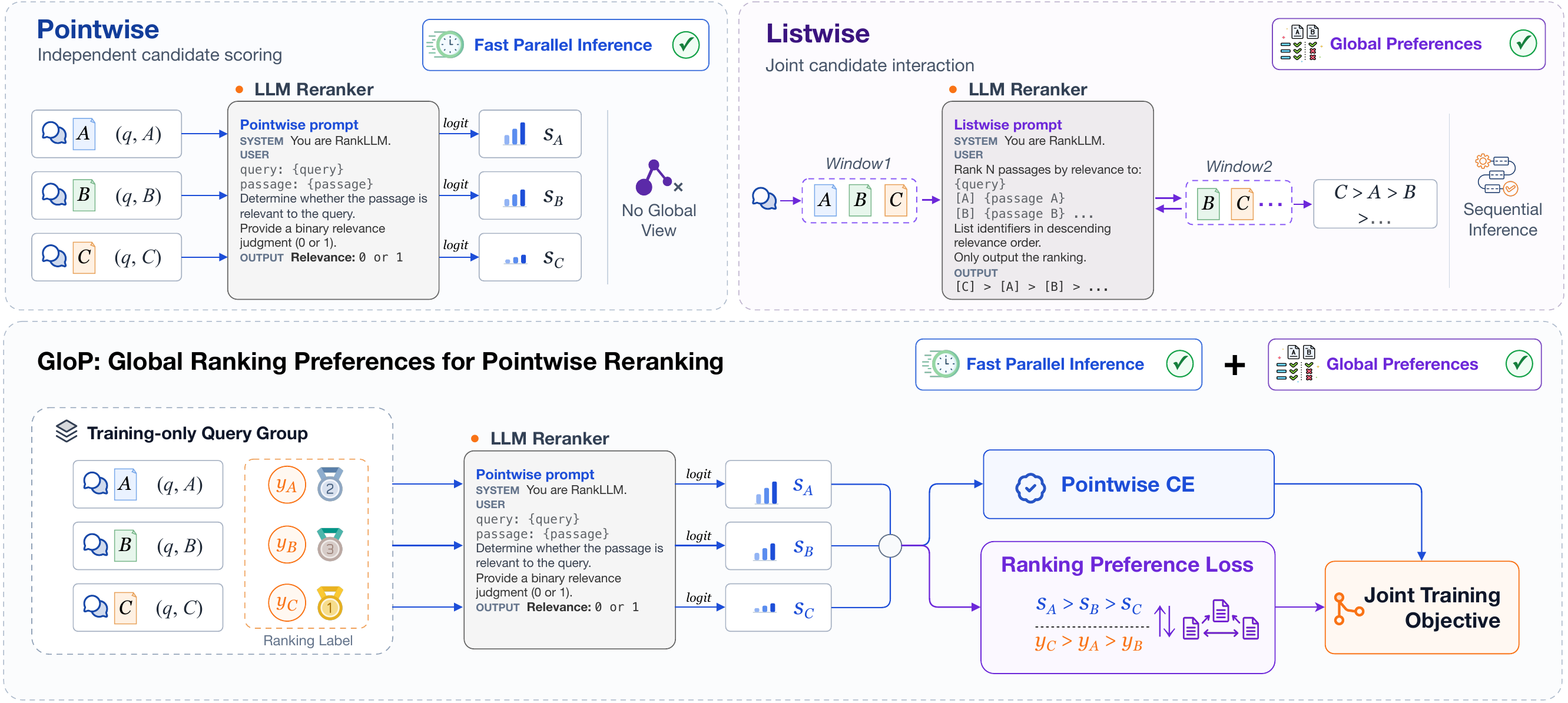}
    \caption{Overview of pointwise, listwise, and \glop{} reranking paradigms. \glop{} learns global ranking preferences during training while retaining independent pointwise scoring at deployment.}
    \label{fig:glop_overview}
\end{figure*}

\textit{Does learning global ranking preferences necessarily require costly listwise inference?} We show that it does not. To this end, we introduce
\textbf{\glop{}}---\emph{\textbf{\textsc{Glo}}bal Ranking Preferences for
\textbf{\textsc{P}}ointwise Reranking}. \glop{} learns global ranking preferences during training while retaining pointwise inference at deployment. Figure~\ref{fig:latency_quality} compares three fine-tuned LLM rerankers under the pointwise, listwise, and \glop{} paradigms. \glop{} occupies the desirable upper-left region by combining stronger effectiveness with low inference latency. 

Figure~\ref{fig:glop_overview} illustrates how \glop{} decouples learning global ranking preferences from listwise inference.  During training, \glop{} groups candidates from the same query, obtains a relevance-token score for each query--passage pair, and applies a RankNet objective \citep{burges2005ranknet} to every strict preference in the observed ordering. Ordinary token cross-entropy and RankNet jointly update the same pointwise reranker. At inference, the reranker uses neither query grouping nor the ranking objective; it scores candidates independently and sorts them by their pointwise scores. This separation distinguishes \glop{} from listwise rerankers that jointly encode candidate windows or generate permutations at deployment. Global ranking preferences are constructed only as training supervision; they do not change the deployed computation graph. \glop{} therefore preserves parallel candidate batching, short relevance responses, and compatibility with existing pointwise reranking pipelines.

We evaluate this design across three backbones on BEIR \citep{thakur2021beir}, BRIGHT \citep{su2024bright}, and TREC-DL \citep{craswell2020trecdl,craswell2021trecdl}. \glop{} outperforms its pointwise and listwise counterparts in all nine evaluated settings while maintaining pointwise-level inference efficiency. Compared with pointwise training on the Qwen3-4B backbone, \glop{} raises the average NDCG@10 from 50.31 to 54.30 on BEIR, from 20.17 to 23.15 on BRIGHT, and from 68.52 to 73.40 on TREC-DL. Its TREC-DL latency is 0.68 seconds per query, identical to that of its pointwise counterpart and substantially lower than the 7.45 seconds required by the corresponding listwise pipeline. Objective, integration, and plug-in studies further examine how global ranking preferences should enter training and whether the objective transfers to existing fine-tuned rerankers.

Our contributions are threefold:
\begin{itemize}
    \item We introduce \glop{}, which decouples learning global ranking preferences from listwise inference. \glop{} achieves listwise-level effectiveness while maintaining pointwise-level inference efficiency.

    \item We show that \glop{} can serve as a plug-in training objective to further enhance existing fine-tuned LLM rerankers, improving 11 of 12 aggregate results without modifying their architectures or inference procedures.

    \item We systematically study \glop{} across three benchmark suites and 22 constituent datasets through controlled paradigm comparisons, strong baseline evaluation, plug-in transfer, objective analysis, and integration studies.
\end{itemize}

%% file: sections/02_related_work.tex
\section{Related Work}

\paragraph{Pointwise LLM rerankers.}
Pointwise rerankers assign one score to each query--passage pair. BERT cross-encoders established this independent scoring interface \citep{nogueira2019bert}, and monoT5 recast it as relevance-token generation \citep{nogueira2020monot5}. Subsequent work has improved pointwise ranking through zero-shot query generation \citep{sachan2022upr}, LLM-generated training examples \citep{bonifacio2022inpars,dai2023promptagator}, ranking-specific T5 objectives \citep{zhuang2023rankt5}, LLM fine-tuning \citep{ma2023rankllama}, and finer-grained relevance labels \citep{zhuang2024finegrained}. Recent reasoning and reinforcement-learning rerankers, including Rank1, ERank, and ProRank, also retain pointwise deployment \citep{weller2025rank1,cai2026erank,li2025prorank}; Qwen3-Reranker similarly derives a score from binary relevance-token probabilities \citep{zhang2025qwen3embedding}. These methods preserve efficient independent scoring, but conventional token supervision leaves the ordering among passages for the same query underconstrained. \glop{} addresses this limitation directly: it retains the same pointwise interface while training its scores against explicit within-query global ranking preferences.

\paragraph{Listwise LLM rerankers.}
Recent work on listwise LLM reranking has explored several directions, including eliciting or distilling list generation, reducing decoding cost, and varying the granularity of candidate comparison. Prompted methods such as RankGPT demonstrated that jointly exposing candidate windows can elicit strong zero-shot rankings \citep{sun2023rankgpt,ma2023listwise}, while RankVicuna and RankZephyr distilled this behavior into open models \citep{pradeep2023rankvicuna,pradeep2023rankzephyr}. To reduce list-generation cost, FIRST derives a complete ranking from the logits of a single decoded token, while ListT5 and LiT5 use more efficient encoder--decoder formulations \citep{reddy2024first,yoon2024listt5,tamber2023lit5}. Other work introduces explicit reasoning or alternative comparison granularity: Rank-R1 and Rearank learn from candidate groups or list outputs \citep{zhuang2025rankr1,zhang2025rearank}, while setwise prompting selects from a small group \citep{zhuang2023setwise}. Despite their different objectives and decoding strategies, these approaches require candidate interaction during deployment. \glop{} instead confines candidate interaction to the construction of training supervision and removes it entirely at inference.

\paragraph{Learning-to-rank objectives.}
Learning-to-rank objectives range from pairwise preference learning, including RankSVM, RankNet, and LambdaRank \citep{joachims2002ranksvm,burges2005ranknet,burges2006lambdarank}, to listwise and metric-aware optimization, including ListNet, ListMLE, ApproxNDCG, LambdaLoss, and NeuralNDCG \citep{cao2007listnet,xia2008listmle,qin2010approxndcg,wang2018lambdaloss,pobrotyn2021neuralndcg}. These objectives directly supervise observed candidate orderings. \glop{} incorporates a learning-to-rank objective into pointwise training, thereby enabling the model to learn global ranking preferences.

%% file: sections/03_method.tex
\section{GloP: Global Ranking Preferences for Pointwise Reranking}

\subsection{Problem Formulation}

For a query $q$, let $\Dq=\{d_i\}_{i=1}^{K}$ be a candidate set. A pointwise LLM reranker receives $(q,d_i)$ and is trained to emit one of two relevance tokens, denoted $+$ and $-$. Let $z_i^{+}$ and $z_i^{-}$ be the corresponding logits at the supervised response position. We define
\begin{equation}
    s_i = z_i^{+}-z_i^{-}, \qquad p_i=\sigma(s_i).
    \label{eq:score}
\end{equation}
The sigmoid is monotonic, so sorting by $p_i$ or $s_i$ yields the same ranking. This scoring rule requires one forward pass per pair and allows all candidates for a query to be batched.

Standard pointwise supervised fine-tuning (SFT) provides absolute supervision for each example but does not directly constrain the relative ordering between $s_i$ and $s_j$. \glop{} adds such constraints during training while leaving Equation~\ref{eq:score} unchanged at inference.

\subsection{Pointwise Relevance Objective}

Let $t_i$ be the target relevance response for $(q,d_i)$. We retain the model's standard token-level autoregressive cross-entropy,
\begin{equation}
    \Lce(q)=-\frac{1}{K}\sum_{i=1}^{K}\log P_{\theta}(t_i\mid q,d_i).
    \label{eq:ce}
\end{equation}
This is the ordinary SFT loss over non-ignored response tokens, rather than a separately introduced classification head. It preserves alignment between training and the $0/1$ relevance-token interface used at deployment.

\subsection{Query-Grouped Global Ranking Preferences}

Training examples are grouped by query. Let $y_i$ denote an oracle grade consistent with the observed strict ordering, such that $y_i>y_j$ when $d_i$ should rank above $d_j$. We construct
\begin{equation}
    \Pq=\{(i,j)\mid y_i>y_j\},
\end{equation}
which contains all $K(K-1)/2$ ordered preferences for a strict ordering of $K$ candidates. The oracle grades $y_i$ determine only which comparisons are supervised; the learned relevance scores remain the token-derived $s_i$ from Equation~\ref{eq:score}.

We apply the RankNet logistic objective to the resulting preference set,
\begin{equation}
    \Lrank(q)=\frac{1}{|\Pq|}\sum_{(i,j)\in\Pq}
    \log\left(1+\exp\left[-(s_i-s_j)\right]\right).
    \label{eq:rank}
\end{equation}
The loss encourages every higher-ranked candidate in the observed group to receive a larger pointwise score. Although each summand is pairwise, complete coverage of the strict order propagates supervision across the full candidate group. This group-wide coverage provides a \emph{global view} of candidate relevance ordering; it does not imply joint candidate encoding or listwise inference.

\subsection{Joint Training and Pointwise Inference}

The final objective is
\begin{equation}
    \Ljoint = \mathbb{E}_{q}\left[\Lce(q)+\lambda\Lrank(q)\right].
    \label{eq:joint}
\end{equation}
The two terms supervise the same token-derived score from complementary views. Equation~\ref{eq:ce} anchors the generated $0/1$ relevance response required by the pointwise interface, while Equation~\ref{eq:rank} constrains score differences across the query group. The joint objective therefore adds global ranking preferences without replacing the deployable relevance-token behavior.

\subsection{Training Cost and Pointwise Deployment}

Query grouping changes only the loss computation. The model still performs the same $K$ query--passage forward evaluations as in pointwise SFT; after obtaining the $K$ scalar scores, \glop{} forms a vectorized pair matrix and evaluates Equation~\ref{eq:rank}. This scalar operation is quadratic in group size but introduces no additional LLM forward pass, so its cost is small relative to model computation.

At inference, only Equation~\ref{eq:score} is evaluated. The ranking loss and query grouping disappear, and the reranker independently scores the $K$ candidates using the same batching and sorting interface as the pointwise baseline. This deployment complexity is the practically important quantity: unlike the evaluated listwise pipeline, \glop{} requires neither sequential windows nor ranking-token generation.

%% file: sections/04_experimental_setup.tex
\section{Experimental Setup}

\input{figures/TABLE_1_main_paradigm}

\subsection{Training Dataset}
We use the open RankZephyr training set \citep{pradeep2023rankzephyr}. Each record provides a query, a group of candidate passages, and their global ordering, but not a binary relevance label for every query--passage pair. We use GPT-5.4 to annotate each pair as relevant or irrelevant for pointwise training with the prompt provided in Section~B.1 of the Technical Supplement, then discard query groups whose pointwise labels are uniformly positive or uniformly negative. The resulting aligned set contains 28,304 queries and 394,153 query--passage instances, averaging 13.93 candidates per query. All experiments use the same filtered query set.

\subsection{Benchmarks}
We evaluate on three public benchmark suites commonly used in recent LLM reranking studies: BEIR, BRIGHT, and TREC-DL \citep{sun2023rankgpt,zhang2025rearank,cai2026erank}. We use NDCG@10 as the evaluation metric \citep{jarvelin2002cumulated}. For BEIR, we follow RankGPT's selection of eight subsets \citep{sun2023rankgpt}: TREC-Covid, NFCorpus, Touch\'{e}-2020, DBPedia, SciFact, Signal-1M, TREC-News, and Robust04 \citep{thakur2021beir}. BRIGHT contains 12 reasoning-intensive retrieval tasks \citep{su2024bright}, while TREC-DL comprises the 2019 and 2020 passage-ranking tracks \citep{craswell2020trecdl,craswell2021trecdl}.

\subsection{Baselines}
\label{sec:baselines}
Our controlled paradigm comparison uses pointwise, listwise, and \glop{} variants initialized from Qwen3-0.6B, Qwen3-4B, and LLaMA-3.1-8B. We separately compare with strong existing baselines: the listwise RankGPT \citep{sun2023rankgpt}, RankZephyr \citep{pradeep2023rankzephyr}, and Rearank \citep{zhang2025rearank} models; the setwise Rank-R1 \citep{zhuang2025rankr1} model; and the pointwise Rank1 \citep{weller2025rank1}, ERank \citep{cai2026erank}, ProRank \citep{li2025prorank}, and Qwen3-Reranker \citep{zhang2025qwen3embedding} models.

\subsection{Implementation Details}
On all three benchmarks, each method reranks the top 100 BM25 candidates retrieved with Pyserini \citep{lin2021pyserini}; evaluation uses the \texttt{rank-llm} pipeline \citep{sharifymoghaddam2025rankllm}. For the comparison on BEIR, we reproduce the Signal-1M, TREC-News, and Robust04 results using the baselines' official checkpoints; all other baseline results are taken from the corresponding papers, where they were reported under the same retrieval setting. Following common practice \citep{sun2023rankgpt,pradeep2023rankzephyr}, listwise inference uses windows of 20 candidates with stride 10 and processes the windows sequentially. All paradigm-study models are fine-tuned in bf16 for one epoch with full-parameter SFT, a learning rate of $5\times10^{-6}$, cosine decay, and a 10\% warm-up ratio. Complete per-task results and prompt formats are provided in the Technical Supplement.

\subsection{Latency Protocol}
To assess inference and deployment efficiency, we measure wall-clock reranking time per query for 100 candidates. To approximate the user-perceived latency of real-world online deployment, we process and time each query separately without cross-query batching, and report the mean over the TREC-DL 2019 dataset. Within each query, pointwise and \glop{} batch the independent query--passage pairs. Listwise inference follows the sliding-window procedure described in Section~4.4.

%% file: figures/TABLE_1_main_paradigm.tex
\begin{table*}[ht]
\centering
\setlength{\tabcolsep}{8pt}
\begin{tabular}{llrrrr}
\toprule
Backbone & Paradigm & BEIR & BRIGHT & TREC-DL & Latency (s) \\
\midrule
Qwen3-0.6B & Pointwise & 44.95 & 12.73 & 65.40 & \textbf{0.31} \\
 & Listwise & 48.80 & 15.83 & 68.98 & 4.25 \\
 & \textbf{GloP} & \textbf{49.60} & \textbf{16.64} & \textbf{69.40} & \textbf{0.31} \\
\midrule
Qwen3-4B & Pointwise & 50.31 & 20.17 & 68.52 & \textbf{0.68} \\
 & Listwise & 52.63 & 17.56 & 72.95 & 7.45 \\
 & \textbf{GloP} & \textbf{54.30} & \textbf{23.15} & \textbf{73.40} & \textbf{0.68} \\
\midrule
LLaMA-3.1-8B & Pointwise & 48.23 & 11.09 & 68.64 & \textbf{1.03} \\
 & Listwise & 52.95 & 17.30 & 72.48 & 9.64 \\
 & \textbf{GloP} & \textbf{53.47} & \textbf{17.82} & \textbf{72.85} & \textbf{1.03} \\
\bottomrule
\end{tabular}
\caption{Controlled paradigm comparison of performance and inference latency. Latency is the average per-query inference time on TREC-DL 2019.}
\label{tab:main_paradigm}
\end{table*}

%% file: sections/05_main_results.tex
\section{Main Results}

\input{figures/TABLE_3_beir_strong_baselines}

\input{figures/TABLE_3_bright_strong_baselines}

\subsection{RQ1: Does GloP Combine Pointwise Efficiency with Listwise Effectiveness?}

Table~\ref{tab:main_paradigm} provides a controlled comparison of the three paradigms under aligned training data and backbones. \glop{} outperforms its pointwise and listwise counterparts across all evaluated backbones and benchmark suites. Qwen3-4B illustrates the pattern: \glop{} outperforms both pointwise and listwise training on BEIR, BRIGHT, and TREC-DL, reaching 54.30, 23.15, and 73.40 NDCG@10, respectively. At a finer granularity, \glop{} outperforms the corresponding pointwise model in 57 of 60 task-level comparisons reported in Section A.3 of the Technical Supplement. These gains span model scales and retrieval tasks rather than being driven by a single benchmark.

The effectiveness gains do not alter deployment. As shown in Figure~\ref{fig:latency_quality}, \glop{} remains in the pointwise latency region at every model scale, whereas listwise reranking is substantially slower because it processes candidate windows sequentially and generates multi-token ranking outputs. For Qwen3-4B, \glop{} and pointwise inference both take 0.68 seconds per query, compared with 7.45 seconds for listwise inference. Together, these results answer RQ1 affirmatively: by learning global ranking preferences, \glop{} outperforms its listwise counterparts while retaining pointwise-level inference efficiency.

\subsection{RQ2: How Does GloP Compare with Strong Reranker Baselines?}

Table~\ref{tab:beir_strong_baselines} reports comparison results on BEIR, whereas Table~\ref{tab:bright_strong_baselines} reports results on BRIGHT. The comparisons cover pointwise methods (ProRank, Qwen3-Reranker, Rank1, and ERank), listwise methods (RankGPT, RankZephyr, and Rearank), and the setwise method Rank-R1. Among them, Rank1, ERank, Rearank, and Rank-R1 incorporate Chain-of-Thought (CoT) reasoning.

On BEIR, \glop{}-4B achieves the best average of 54.30 NDCG@10, outperforming Qwen3-Reranker-4B and RankGPT by 0.47 and 0.52 points, respectively. It leads on Covid, NFCorpus, and Robust04, indicating that the aggregate improvement is not driven by one collection. The gains are not uniform across every subset: Qwen3-Reranker remains stronger on Touch\'{e}-2020, while ProRank leads SciFact. On BRIGHT, \glop{}-4B obtains the highest aggregate score of 23.2, exceeding the 14B ERank model. It leads four tasks spanning StackExchange, Coding, and Theorem-based retrieval. Across both BEIR and BRIGHT, \glop{}-4B outperforms every displayed 7B--14B baseline. It also surpasses all evaluated CoT-enhanced rerankers, including Rank-R1, Rearank, Rank1, and both ERank variants, without requiring CoT generation or listwise inference.

\begin{figure}[!t]
    \centering
    \includegraphics[width=\columnwidth]{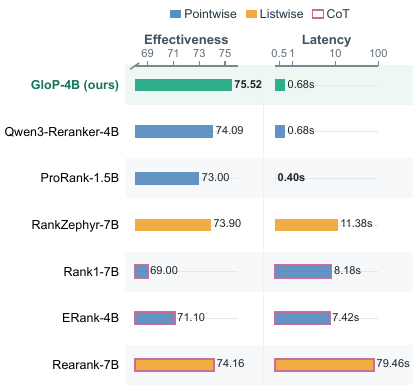}
    \caption{TREC-DL 2019 effectiveness (NDCG@10) and latency of representative rerankers. \glop{} achieves the highest displayed effectiveness while retaining low latency.}
    \label{fig:sota_latency}
\end{figure}

Figure~\ref{fig:sota_latency} extends the baseline comparison to TREC-DL 2019 by jointly reporting effectiveness and inference latency. \glop{}-4B reaches 75.52 NDCG@10 at 0.68 seconds per query. It achieves the highest displayed effectiveness while remaining in the sub-second pointwise regime and is only 0.28 seconds slower than the much smaller ProRank-1.5B. By contrast, the evaluated listwise and CoT-enhanced baselines require 7.42--79.46 seconds. Listwise rerankers commonly process sliding candidate windows sequentially and autoregressively generate multi-token ranking sequences, which are substantially longer than the single relevance-token output of pointwise rerankers. CoT-enhanced rerankers add further autoregressive decoding to generate reasoning traces, making their latency dependent on the generated reasoning length. The comparison highlights \glop{}'s favorable operating point relative to strong baselines: high ranking effectiveness together with fast pointwise inference. The same effectiveness--efficiency pattern also appears in the controlled comparison of RQ1. Detailed results for both TREC-DL 2019 and TREC-DL 2020 are provided in Section A.1 of the Technical Supplement.

\subsection{RQ3: Can GloP Further Improve Existing Fine-Tuned LLM Rerankers?}

\begin{figure}[t]
    \centering
    \includegraphics[width=\columnwidth]{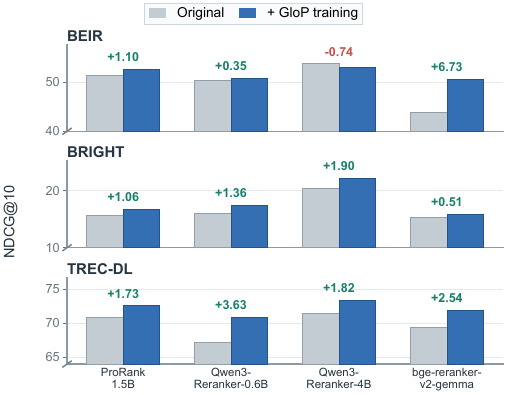}
    \caption{Plug-in transfer to existing fine-tuned LLM rerankers; annotations show absolute NDCG@10 changes.}
    \label{fig:plugin_transfer}
\end{figure}

Figure~\ref{fig:plugin_transfer} applies \glop{} as continued training to four existing fine-tuned LLM rerankers. Across four rerankers and three benchmark suites, \glop{} improves 11 of the 12 aggregate results. The gains span all three benchmarks for ProRank-1.5B, Qwen3-Reranker-0.6B, and bge-reranker-v2-gemma, as well as BRIGHT and TREC-DL for Qwen3-Reranker-4B. The largest gain is 6.73 points on BEIR for bge-reranker-v2-gemma, followed by 3.63 points on TREC-DL for Qwen3-Reranker-0.6B. The only decrease is 0.74 points on BEIR for Qwen3-Reranker-4B. These broad improvements support the use of \glop{} as a transferable objective to strengthen already fine-tuned pointwise LLM rerankers without changing their inference procedure. 

%% file: figures/TABLE_3_beir_strong_baselines.tex
\begin{table*}[ht]
\centering
\normalsize
\setlength{\tabcolsep}{2.0pt}
\renewcommand{\arraystretch}{1.03}
\begin{tabular*}{\textwidth}{@{}lll|@{\extracolsep{\fill}}*{8}{c}|c@{}}
\toprule
Method & Params. & Inference & Covid & NFC. & Touch\'{e} & DBP. & SciF. & Signal & News & Robust04 & Avg. \\
\midrule
BM25 & -- & First stage
& 59.47 & 33.75 & 44.22 & 31.80 & 67.89 & 33.05 & 39.52 & 40.70 & 43.80 \\
RankGPT & GPT-4 & Listwise
& 84.92 & 39.05 & \underline{36.47} & 45.79 & 77.61 & \underline{34.20} & 51.24 & 60.98 & 53.78 \\
RankZephyr & 7B & Listwise
& 83.54 & 38.38 & 31.01 & 44.34 & 75.18 & 31.44 & \textbf{52.35} & 54.19 & 51.30 \\
Rank-R1 & 7B & Setwise+CoT
& 82.20 & 35.97 & 29.00 & 43.43 & 74.47 & 33.08 & 50.60 & 54.46 & 50.40 \\
Rearank & 7B & Listwise+CoT
& 81.28 & 35.20 & 36.10 & 45.23 & 75.02 & \textbf{35.95} & \underline{51.67} & 56.89 & 52.17 \\
ProRank & 1.5B & Pointwise
& 80.43 & 36.38 & 35.22 & 45.52 & \textbf{80.85} & 30.62 & 50.33 & 52.89 & 51.53 \\
Qwen3-Reranker & 4B & Pointwise
& \underline{84.99} & \underline{39.25} & \textbf{38.52} & \textbf{46.65} & \underline{79.89} & 33.29 & 50.96 & 56.71 & \underline{53.83} \\
Rank1 & 7B & Pointwise+CoT
& 81.90 & 36.20 & 22.80 & 38.90 & 77.20 & 26.54 & 43.89 & \underline{64.42} & 48.98 \\
ERank & 4B & Pointwise+CoT
& 79.60 & 35.10 & 29.90 & 39.10 & 73.10 & 28.75 & 46.12 & 61.98 & 49.21 \\
ERank & 14B & Pointwise+CoT
& 81.80 & 35.00 & 31.30 & 38.50 & 74.20 & 26.93 & 44.21 & 62.54 & 49.31 \\
\midrule
\textbf{GloP (ours)} & \textbf{4B} & \textbf{Pointwise}
& \textbf{86.77} & \textbf{39.77} & 35.14 & \underline{46.17} & 78.75 & 31.69 & 51.30 & \textbf{64.76} & \textbf{54.30} \\
\bottomrule
\end{tabular*}
\caption{Results (NDCG@10) on each subset of the BEIR benchmark. \textbf{Bold}: best; \underline{underline}: runner-up.}
\label{tab:beir_strong_baselines}
\end{table*}

%% file: figures/TABLE_3_bright_strong_baselines.tex
\begin{table*}[t]
\centering
\normalsize
\setlength{\tabcolsep}{0.8pt}
\renewcommand{\arraystretch}{1.08}
\begin{tabular*}{\textwidth}{@{}l<{\hspace{3.5pt}}|@{\extracolsep{\fill}}>{\hspace{3.5pt}}c*{5}{c}c<{\hspace{3.5pt}}|>{\hspace{3.5pt}}cc<{\hspace{2pt}}|>{\hspace{2pt}}ccc<{\hspace{3.5pt}}|>{\hspace{3.5pt}}c@{}}
\toprule
\multirow{2}{*}{Method} &
\multicolumn{7}{c|}{\textbf{StackExchange}} &
\multicolumn{2}{c|}{\textbf{Coding}} &
\multicolumn{3}{c|}{\textbf{Theorem-based}} &
\multirow{2}{*}{Avg.} \\
& Bio. & Earth & Econ. & Psy. & Rob. & Stack. &
Sus. & Leet. & Pony & AoPS & TheoQ. & TheoT. & \\
\midrule
BM25
& 18.2 & 27.9 & 16.5 & 13.4 & 10.9 & 16.3
& 16.1 & 24.7 & 4.3 & 6.5 & 7.3 & 2.1 & 13.7 \\
RankGPT (GPT-4)
& \textbf{33.8} & 34.2 & 16.7 & 27.0 & 22.3 & \textbf{27.7}
& 11.1 & 3.4 & 15.6 & 1.2 & 0.2 & 8.6 & 17.0 \\
RankZephyr-7B
& 21.9 & 23.7 & 14.4 & 10.3 & 7.6 & 13.7
& 16.6 & 24.7 & 6.5 & 6.8 & 2.0 & 7.3 & 13.0 \\
Rank-R1-7B
& 23.4 & 29.2 & 16.4 & 23.0 & 17.0 & 10.9
& \underline{25.9} & 15.8 & 4.8 & 5.8 & 7.1 & 9.3 & 15.7 \\
Rearank-7B
& 23.2 & 26.7 & 17.2 & 22.7 & 18.2 & 16.7
& 25.3 & 26.8 & 7.2 & 7.5 & 7.7 & 9.7 & 17.4 \\
ProRank-1.5B
& 16.7 & 28.2 & 13.4 & 20.9 & 14.5 & 17.1
& 19.4 & 19.7 & 7.4 & 9.5 & 11.8 & 9.9 & 15.7 \\
Qwen3-Reranker-4B
& 24.1 & 33.7 & 18.3 & 25.2 & \underline{22.8} & \underline{24.0}
& 22.3 & \textbf{33.0} & 7.9 & \underline{9.9} & \underline{12.6} & 10.9 & 20.4 \\
Rank1-7B
& \underline{31.6} & 34.4 & 18.0 & 23.5 & 16.7 & 18.6
& 22.9 & 20.1 & 9.4 & 4.5 & 9.4 & 9.9 & 18.2 \\
ERank-4B
& 30.4 & \underline{42.5} & 21.5 & 27.7 & 22.4 & 22.9
& 24.0 & \underline{31.6} & 14.6 & \textbf{11.0} & 12.1 & 11.4 & 22.7 \\
ERank-14B
& 31.2 & \textbf{43.6} & \textbf{25.8} & \underline{27.8} & \textbf{23.1} & 23.9
& 24.6 & 29.8 & \underline{16.8} & 8.6 & 10.5 & \textbf{11.9} & \underline{23.1} \\
\midrule
\textbf{GloP-4B (ours)}
& 30.8 & 41.2 & \underline{22.8} & \textbf{30.7} & 19.7 & 22.3
& \textbf{27.5} & 31.4 & \textbf{19.9} & 7.3 & \textbf{12.8} & \underline{11.5} & \textbf{23.2} \\
\bottomrule
\end{tabular*}
\normalsize
\caption{Results (NDCG@10) on each subset of the BRIGHT benchmark. \textbf{Bold}: best; \underline{underline}: runner-up.}
\label{tab:bright_strong_baselines}
\end{table*}

%% file: sections/06_analysis.tex
\section{Objective and Integration Analysis}
\label{sec:analysis}

\input{figures/TABLE_3_ablations}

\subsection{Why Joint Supervision Matters}

Table~\ref{tab:objective_ablation} compares training with CE-only, RankNet-only, and their joint objective for Qwen3-0.6B and Qwen3-4B. The joint objective performs best across all backbones and benchmark suites, confirming that absolute relevance and global ranking preferences are complementary. CE preserves the $0/1$ relevance-token interface, whereas RankNet constrains within-query score differences. The RankNet-only objective outperforms the CE-only objective for Qwen3-0.6B but becomes unstable for Qwen3-4B, with BEIR and BRIGHT dropping sharply to 36.12 and 4.77. Using only the RankNet ranking loss may cause catastrophic forgetting of the model's ability to discriminate between the 0 and 1 relevance tokens. In other words, RankNet can improve relative score differences without preserving absolute relevance-token discrimination. Joint supervision addresses this problem: CE anchors the $0/1$ token probabilities, while RankNet learns global ranking preferences.

\subsection{How Should Global Ranking Preferences Be Integrated?}

\input{figures/TABLE_4_integration_comparison}

Pointwise relevance labels and within-query rankings provide pointwise discrimination and listwise ranking signals, respectively. We compare four ways to integrate these signals. \emph{Data-level} integration mixes pointwise and listwise examples while retaining the standard autoregressive SFT loss. \emph{Prompt-level} integration uses a single candidate-window prompt to elicit both binary relevance judgments and a ranking sequence. \emph{RL-level} integration, represented by ERank, incorporates the ranking signal through reinforcement learning. \emph{Loss-level} integration, instantiated by \glop{}, keeps every input pointwise and jointly applies CE and RankNet to the same token-derived scores. Exact prompts are provided in the Technical Supplement.

Table~\ref{tab:integration_comparison} shows that loss-level integration is the only strategy with positive gains on every benchmark suite for both backbones. Data-level integration degrades performance on BRIGHT, while prompt-level and RL-level integration yield inconsistent results across different backbones and benchmark suites, with improvements in some settings but degradation in others. These results show that combining pointwise discrimination and listwise ranking signals at the loss level is more effective and stable than integrating them through training examples, prompts, or reinforcement learning. By applying CE and RankNet to the same pointwise scores, \glop{} preserves absolute relevance discrimination while directly learning global ranking preferences.

\subsection{Ranking Weight and Optimization Dynamics}

\begin{figure}[t]
    \centering
    \includegraphics[width=\columnwidth]{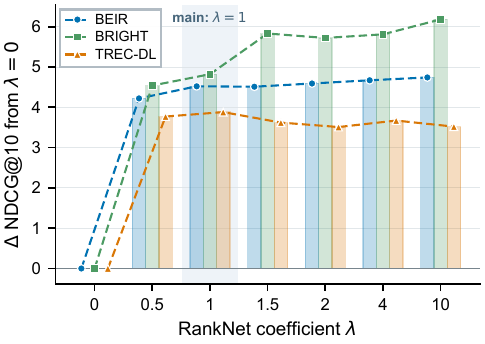}
    \caption{Sensitivity to the RankNet coefficient for the Qwen3-0.6B backbone. The shaded setting ($\lambda=1$) is used in the main experiments.}
    \label{fig:weight_sensitivity}
\end{figure}

Figure~\ref{fig:weight_sensitivity} examines how the weight of the RankNet loss affects \glop{} across the three benchmark suites. Increasing the weight $\lambda$ from 0 to 0.5 produces a marked performance jump on every suite, demonstrating the importance of global ranking preference supervision. As $\lambda$ increases further, BEIR and TREC-DL broadly plateau, while BRIGHT generally benefits from larger coefficients despite a non-monotonic trend. We therefore use $\lambda=1$ across all experiments instead of tuning it separately for each benchmark.

\begin{figure}[t]
    \centering
    \includegraphics[width=\columnwidth]{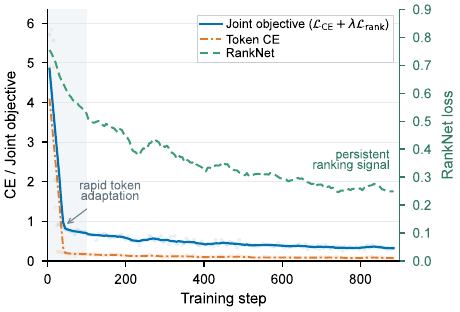}
    \caption{Training dynamics of Qwen3-0.6B under the \glop{} paradigm. Token CE and the joint objective use the left axis; RankNet uses the right axis.}
    \label{fig:training_loss}
\end{figure}

Figure~\ref{fig:training_loss} analyzes the evolution of the CE loss, RankNet loss, and joint objective during \glop{} training. CE decreases rapidly at the beginning of training, indicating that the model adapts quickly to pointwise relevance discrimination. Learning global ranking preferences is more difficult, so RankNet decreases more gradually and remains active after CE has largely converged, continuing to constrain within-query ordering. Accordingly, the joint objective continues to decrease after the initial rapid drop in CE. This sustained ranking signal helps prevent overfitting to pointwise supervision, while CE preserves the deployable relevance-token interface.

\FloatBarrier

%% file: figures/TABLE_3_ablations.tex
\begin{table}[t]
\centering
\small
\setlength{\tabcolsep}{3.4pt}
\begin{tabular}{llrrr}
\toprule
Backbone & Objective & BEIR & BRIGHT & TREC-DL \\
\midrule
Qwen3-0.6B & CE only & 45.08 & 11.80 & 65.52 \\
 & RankNet only & 47.99 & 13.39 & 68.74 \\
 & \textbf{CE + RankNet} & \textbf{49.60} & \textbf{16.64} & \textbf{69.40} \\
\midrule
Qwen3-4B & CE only & 50.31 & 20.17 & 68.52 \\
 & RankNet only & 36.12 & 4.77 & 67.28 \\
 & \textbf{CE + RankNet} & \textbf{54.30} & \textbf{23.15} & \textbf{73.40} \\
\bottomrule
\end{tabular}
\caption{Performance of different training objectives.}
\label{tab:objective_ablation}
\end{table}

%% file: figures/TABLE_4_integration_comparison.tex
\begin{table}[t]
\centering
\small
\setlength{\tabcolsep}{3.2pt}
\begin{tabular}{llrrr}
\toprule
Backbone & Integration & BEIR & BRIGHT & TREC-DL \\
\midrule
Qwen3-0.6B & Data-level & +1.36 & -2.84 & +0.99 \\
 & Prompt-level & +4.57 & +2.65 & +3.82 \\
 & \textbf{Loss-level (GloP)} & \textbf{+4.65} & \textbf{+3.91} & \textbf{+4.00} \\
\midrule
Qwen3-4B & Data-level & +0.28 & -1.08 & +1.05 \\
 & Prompt-level & +1.85 & -2.13 & +3.84 \\
 & RL-level (ERank) & -1.10 & +2.53 & +0.38 \\
 & \textbf{Loss-level (GloP)} & \textbf{+3.99} & \textbf{+2.98} & \textbf{+4.88} \\
\bottomrule
\end{tabular}
\caption{NDCG@10 gains over pointwise SFT for alternative integration strategies.}
\label{tab:integration_comparison}
\end{table}

%% file: sections/07_conclusion.tex
\section{Conclusion}

We introduced \glop{}, a training paradigm that learns query-level ranking preferences while preserving independent pointwise scoring at inference. Across three backbones on BEIR, BRIGHT, and TREC-DL, \glop{} consistently improves pointwise rerankers while preserving pointwise latency. It is also competitive with or superior to strong listwise and CoT-enhanced baselines, without requiring listwise or reasoning generation at deployment. As a plug-in training objective, \glop{} delivers broad improvements across existing fine-tuned LLM rerankers without changing their inference procedures. Our systematic analyses further confirm the complementary roles of absolute relevance supervision and global ranking preferences, showing that comparison-aware learning does not require listwise inference. Future work will address conflicts between the two signals under noisy labels and incomplete judgments.